\documentclass[letterpaper]{article} 
\usepackage{aaai2027}  
\nocopyright
\usepackage[hyphens]{url}  
\usepackage{graphicx} 
\usepackage{natbib}  
\usepackage{caption} 
\usepackage{algorithm}
\usepackage{algorithmic}

\usepackage{newfloat}
\usepackage{listings}
\DeclareCaptionStyle{ruled}{labelfont=normalfont,labelsep=colon,strut=off} 
\floatstyle{ruled}
\newfloat{listing}{tb}{lst}{}
\floatname{listing}{Listing}

\usepackage{booktabs}
\usepackage{amsmath}
\usepackage{amssymb}
\usepackage{upgreek}
\usepackage{bm}
\newcommand{\change}[1]{%
  \raisebox{0.2ex}{\scriptsize #1}%
}
\usepackage{multirow}
\usepackage[table]{xcolor}
\title{Robust Advisory Autonomy for Traffic Optimization \\ via Hierarchical Adversarial Reinforcement Learning}
\author{
    Haohan Yang\textsuperscript{\rm 1,2}, Bizhao Pang\textsuperscript{\rm 1,2}, Duc-Thinh Pham\textsuperscript{\rm 1,3}, Sameer Alam\textsuperscript{\rm 1,2,}\corresponding
}
\affiliations{
    \textsuperscript{\rm1}Air Traffic Management Research Institute, Nanyang Technological University, Singapore\\
    \textsuperscript{\rm2}School of Mechanical and Aerospace Engineering, Nanyang Technological University, Singapore\\
    \textsuperscript{\rm3}Center for AI Research, VinUniversity, Hanoi, Vietnam
}

\begin{document}

\maketitle

\begin{abstract}
Centralized coordination of autonomous agents' movements improves operational performance of multi-agent traffic systems, but the large-scale deployment of full autonomy remains constrained by safety-assurance requirements. Advisory autonomy, in which a centralized policy generates real-time driving advisories to human operators, practically integrates system-level coordination with human oversight to ensure operational safety. However, human involvement introduces two inherent sources of variability, i.e., compliance errors and partial participation. To address these issues, we develop hierarchical action-adversarial reinforcement learning, wherein an adversary models human non-compliance through structured action deviations, while the advisory policy is optimized for robustness against their worst-case effects. In addition, an inter-agent autoregressive mechanism is designed to sequentially generate joint guidance for participating human operators, thereby enabling adaptive coordination across varying participation configurations. We conduct extensive experiments in both airport surface and roadway traffic systems under diverse forms of human non-compliance. Compared to competing baselines, our approach demonstrates superior robustness in maintaining safety while minimally compromising traffic efficiency.
\end{abstract}

\begin{links}
     \link{Code}{https://github.com/yhh-IV/HA2}
\end{links}

\section{Introduction}
Advisory autonomy provides valuable support for human-in-the-loop traffic systems, such as airport surface operations \cite{Olusayo2021} and mixed-autonomy roadway systems \cite{Cho2026}, where fully autonomous operation remains difficult to deploy due to safety-assurance constraints \cite{Yang2026}. Such a paradigm provides a practical pathway for intelligent transportation management by effectively integrating human intelligence with data-driven optimization. Specifically, it enables centralized decision support that generates real-time operational guidance for decentralized execution by human operators, who exercise contextual decision-making authority to ensure safety while following this guidance to optimize traffic performance across multiple objectives, such as throughput maximization \cite{Hasan2024} and energy efficiency \cite{Chen2022}.
\begin{figure}[t]
\centering
\includegraphics[width=0.95\columnwidth]{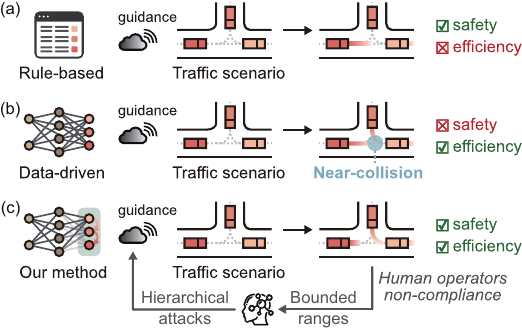} 
\caption{Overview of advisory autonomy methods. (a) Rule-based
methods offer safe but inefficient driving guidance. (b) Data-driven methods can improve traffic efficiency but suffer from human operators' compliance errors. (c) Our method leverages hierarchically structured adversarial attacks to enhance policy robustness against different compliance errors, thereby ensuring operational safety with minimal compromise to traffic efficiency.}
\label{overview}
\end{figure}

In contrast to instantaneous control algorithms, human operators inevitably struggle to follow rapidly changing control commands \cite{Bhardwaj2026}. To facilitate human operators' compliance with driving advisories, it is more appropriate to provide high-level guidance in advisory autonomy \cite{Li2024}. Specifically, they are merely required to follow coarse-grained guidance, such as expected speed, over a predefined period \cite{Asadi2021}. Given this sequential decision-making formulation, a series of data-driven approaches, such as reinforcement learning (RL), have been developed. Nevertheless, prior studies generally assume that human operators can promptly follow driving advisories, while ignoring two sources of variability in real-world settings \cite{Kim2025}. One is that human operators inevitably exhibit compliance errors, including response delays, execution deviations, etc. The other is that driving advisories may not be consistently available to all human operators in real-world settings.

To address these challenges, we propose \textit{hierarchical action-adversarial (HA2) RL}, a robust learning framework that sequentially incorporates high-level decision-making violation and low-level execution deviations into policy optimization. In contrast to conventional approaches (Figures \ref{overview}a,b), HA2 (Figure \ref{overview}c) explicitly injects different forms of adversarial attacks to simulate human operators' non-compliance during policy training. This design merely assumes an approximate bound on such non-compliance, rather than relying on prior knowledge of the underlying distribution. To further enhance adaptability when the set of advisory-compliant human operators varies, an inter-agent autoregressive (IAR) mechanism is developed to jointly generate coarse-grained guidance exclusively for these operators. Without architectural redesign or parameter retraining, the advisory policy can flexibly generalize across variable participation ratios of human operators under different traffic densities. Through the proposed holistic framework for robust learning, we can obtain an advisory autonomy policy that effectively optimizes traffic flow despite human operators' variability in real-world applications. The contributions of this work are summarized as follows:
\begin{itemize}
\item We introduce HA2, a robust RL framework that hierarchically models human operators' compliance errors at decision-making and execution levels. By optimizing the advisory policy against worst-case adversarial attacks within bounded ranges, HA2 improves robustness to different types of real-world compliance errors.
\item We develop an IAR mechanism that generates coordinated coarse-grained guidance for advisory-compliant human operators. With permutation-invariant embeddings from graph-based traffic encoding, it enables a cardinality-agnostic policy to generalize across varying sets of compliant human operators.
\item We provide extensive validation across heterogeneous traffic modalities, including airport surface and roadway, using a comprehensive suite of metrics that assess safety and throughput efficiency, demonstrating the effectiveness and robustness of the proposed framework.
\end{itemize}

\section{Related Work}
\subsection{Advisory Autonomy for Traffic Systems}
Advisory autonomy refers to a decision-support paradigm that provides operational guidance to human operators, enabling traffic optimization where fully autonomous operation remains impractical \cite{Jameel2023}. Driving advisories can be instantiated in different forms, e.g., acceleration and velocity \cite{Li2024}. Acceleration guidance directs human drivers by recommending optimal control action, which holds potential for stronger theoretical performance guarantees. However, human operators may struggle to follow this guidance, as it requires fine-grained control maneuvers. In contrast, velocity guidance specifies an expected speed to be maintained over the hold duration. Its greater executability for human operators has therefore motivated broader research attention \cite{Cho2026}.

Existing methods can be broadly divided into three categories, i.e., rule-based, model-based and data-driven. Rule-based methods generally coordinate multiple traffic agents using a priority-based yield-or-proceed strategy, where priorities are determined by spatial \cite{Dresner2008} or temporal \cite{Lv2021} separation. Model-based approaches determine operational guidance by explicitly modeling the traffic dynamics \cite{Evertse2017, Soltani2020}. For example, mixed-integer linear programming (MILP) was developed to generate conflict-free taxiing guidance, thereby reducing fuel consumption associated with speed changes \cite{Soltani2020}. Although such methods provide strong interpretability, their computational complexity may become prohibitive for large-scale traffic scenarios. Data-driven approaches, including generative adversarial imitation learning (GAIL) \cite{Pham2022}, RL, etc., demonstrate better scalability and adaptability. Compared with other approaches that rely on expert demonstrations, RL has been widely adopted for learning advisory autonomy policies due to its exploratory trial-and-error manner. Nevertheless, the simulation-to-reality gap limits the practical deployment of RL-based approaches, especially given the inherent behavioral uncertainty in human operators.

\subsection{Action Robust Reinforcement Learning}
Action robust RL provides an effective approach to mitigating the sim-to-real gap arising from behavioral (action) uncertainties \cite{Moos2022}. These methods commonly enhance robustness by exposing policies to action uncertainties during RL training, such as stochastic perturbations, adversarial disturbances, etc. Domain randomization has been employed to enhance policy robustness by injecting stochastic human compliance errors \cite{Kim2025}. Its effectiveness relies on a well-aligned error distribution, while reliably identifying such a distribution remains challenging because compliance errors may vary substantially across human operators with varying levels of driving experience. Group distributionally robust (GDR) RL provides an alternative approach by organizing heterogeneous human compliance errors into distinct behavior groups, subsequently optimizing the policy against the worst-case distribution over these groups \cite{Xu2023}. In comparison, adversarial learning merely requires specifying a plausible perturbation boundary, within which the adversary identifies the most performance-degrading compliance errors to enhance the policy robustness \cite{Tessler2019, Liu2024}. Existing studies have investigated adversarial learning to address transition probability uncertainty and policy execution uncertainty, respectively, in simplified experimental settings \cite{Ilahi2022}. Nevertheless, their hierarchical integration remains largely underexplored, especially in variable-size multi-agent settings.

\section{Methodology}
\begin{figure*}[t]
\centering
\includegraphics[width=0.95\textwidth]{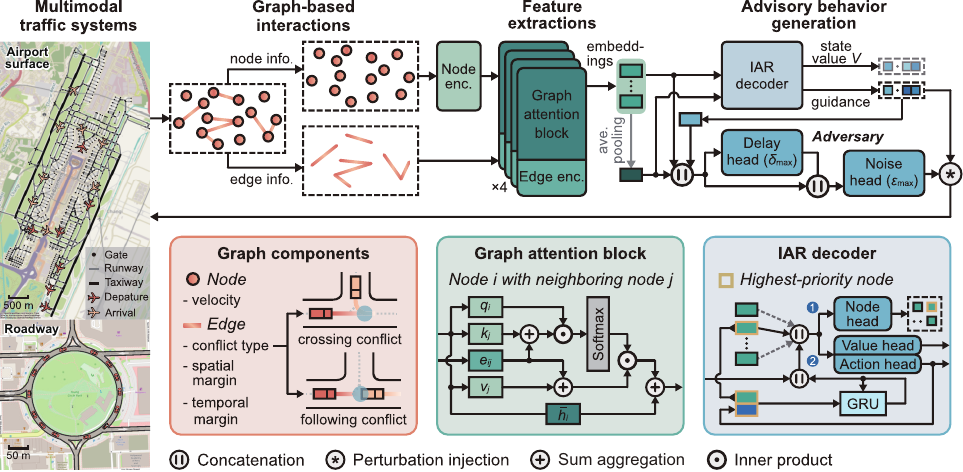} 
\caption{Overview of the HA2 RL framework for robust advisory autonomy across multimodal traffic systems. With permutation-invariant embeddings from graph-based traffic encoding, the IAR decoder sequentially generates joint guidance for human operators, enabling effective coordination under variable participation. Meanwhile, an adversary models human imperfect compliance through structured action attacks, enhancing the advisory policy's robustness to worst-case compliance errors.}
\label{framework}
\end{figure*}

\subsection{Preliminary}
In advisory autonomy, our objective is to coordinate the motion of human-operated agents through driving guidance, thereby maximizing system-level efficiency while ensuring safety. This problem can be naturally formulated as an action robust Markov decision process (AR-MDP). At each time step $t$, the advisory policy observes an environment state $\mathbf{s}_t$ and generates a joint coarse-grained guidance $\mathbf{a}_t$. However, human operators may not comply perfectly with the guidance, resulting in the executed action being $\mathbf{a}^\mathcal{H}_t$. Conditioned on this executed action, the environment produces an immediate reward $r$ and transitions to a new state $\mathbf{s}_{t+1}$. Such a formulation explicitly accounts for discrepancies between advisory and executed actions, supporting the learning of robust advisory policies under human operators' non-compliance.

\subsubsection{State observation.} For a varying number of human-operated agents within a traffic system, we employ a graph-based representation of the overall traffic state \cite{Jin2023}, as shown in Figure \ref{framework}. Accordingly,
\begin{equation}
\mathbf{s}_t=\mathcal{G}_t=\left(\mathbf{V}_t, \mathbf{E}_t\right)
\end{equation}
wherein $\mathbf{V}_t\in \mathbb{R}^{|\mathcal{V}_t|}$ denotes the motion velocities of all agents (nodes within $\mathcal{V}$) at timestep $t$. $\mathbf{E}_t$ exists only when the two agents exhibit a potential conflict within their preview distances. Each edge comprises three attributes, i.e., conflict type, spatial margin $\Delta p$, and temporal margin $\Delta \tau$. Moreover, all elements within the graph $\mathcal{G}$ are normalized to the range [0, 1] to ensure consistent scaling.

\subsubsection{Action space.} The advisory policy generates a joint guidance action $\mathbf{a}_t\in \mathbb{R}^{|\mathcal{V}_t|}$. In this study, the individual action space consists of several coarse-grained advisory actions, each corresponding to a different expected speed. Although human operators are assumed to follow the guidance, their response delays and execution deviations are inevitable in practice. Consequently, the human-executed joint action $\mathbf{a}^\mathcal{H}_t$ depends on the guided action $\mathbf{a}_t$ in a potentially uncertain manner.

\subsubsection{Reward functions.} Two reward terms $r_{\text{pro}}$, $r_{\text{safe}}$ are designed to maximize traffic efficiency while ensuring safety. These reward terms are computed as
\begin{equation}
    \begin{cases}
    r_{\mathrm{pro}}=\Delta d / \Delta d_{\max} \\
    r_{\mathrm{safe}}=-2 \cdot \Delta d / \Delta d_{\max} \cdot 1_{\left\{\left(\Delta p<\Delta p_{\min} \right) \cup\left(\Delta \tau<\Delta \tau_{\min} \right)\right\}}
    \end{cases}
\end{equation}
where $\Delta d$ and $\Delta d_{\max}$ denote the actual and maximum travel distances per time step, respectively. $\Delta p_{\min}$ and $\Delta\tau_{\min}$ are the minimum allowable spatial and temporal margins between two agents within the traffic system, respectively. This formulation encourages the human-operated agent to initiate prompt deceleration once the prescribed safety margin is violated. Notably, the $r_\mathrm{safe}$ penalizes only the agent with lower right-of-way priority. At each timestep, the total reward is described as $r=r_\mathrm{pro}+r_\mathrm{safe}$.

\subsection{Action-adversarial RL for Robust Advisory Autonomy}
Given the interaction graph of all human-operated agents in the traffic system, action-adversarial RL jointly trains two competing policies, namely, advisory and adversary, as illustrated in Figure \ref{framework}. The advisory policy generates guidance actions $\mathbf{a}\sim\pi_\theta(\cdot \mid \mathbf{s})$ for the human operators. Meanwhile, the adversary policy simulates compliance errors, including response delay $\bm{\updelta} \sim {\nu_\phi}(\cdot \mid \mathbf{s}, \mathbf{a})$ and execution deviation $\bm{\upvarepsilon} \sim {\nu_\phi}(\cdot \mid \mathbf{s}, \mathbf{a}, \bm{\updelta})$, thereby enhancing the advisory policy's robustness through adversarial perturbations during training.

\subsubsection{Advisory branch.}
We establish a cardinality-agnostic encoder-decoder network structure that generates coarse-grained guidance for each agent. The node encoder maps the features of each node $i$ to an initial representation $\mathbf{h}_i^0\in\mathbb{R}^{64}$. Within the graph attention block \cite{Shi2021}, it is transformed into $\mathbf{q}_i^0$, $\mathbf{k}_i^0$, $\mathbf{v}_i^0$ through a dimension-preserving projection, respectively. Meanwhile, the edge encoder maps the features of the edge connecting node $i$ to its neighboring node $j\in\mathcal{N}(i)$ to an initial representation $\mathbf{e}_{ij}^0\in\mathbb{R}^{64}$. Accordingly, the attention scores can be calculated as
\begin{equation}
\alpha_{ij}^{\ell}=\underset{j \in \mathcal{N}(i)}{\operatorname{softmax}}\left(\frac{\mathbf{q}_i^{\ell} \cdot\left(\mathbf{k}_j^{\ell}+\mathbf{e}_{i j}^{\ell}\right)}{\sqrt{d_{\mathbf{h}}}}\right)
\end{equation}
wherein $d_\mathbf{h}\!=\!64$ is the dimension of $\mathbf{h}$. $\ell\!\in\!\{1, \ldots, L\}$ denotes the number of blocks. Then the node representation is transformed as
\begin{equation}
\tilde{\mathbf{h}}_i^{\ell}=\sum\nolimits_{j \in \mathcal{N}(i)} \alpha_{i j}^{\ell}\left(\mathbf{v}_j^{\ell}+\mathbf{e}_{i j}^{\ell}\right)
\end{equation}
The representation $\mathbf{h}_i^\ell$ can be aggregated by a projection of its previous-block representation ${\bar{\mathbf{h}}}_i^{\ell-1}$ and ${\tilde{\mathbf{h}}}_i^\ell$. After multiple iterative blocks, the final embedding of each agent $i$ is given by $\mathbf{h}_i^L$, and their average yields a system-level representation $\mathbf{g}=\sum_{i \in \mathcal{V}_t} \mathbf{h}_i^L/ |\mathcal{V}_t|$.

The IAR decoder consists of two stages. In the first stage, the node head computes priority scores for remaining agents based on the concatenated representation of node embeddings $\mathbf{h}^L$, the average embedding $\mathbf{g}$, and the recurrent hidden representation $\mathbf{c}$ of previously committed agent-action pairs. Thereafter, in the second stage, the action head determines the guided behavioral decisions for the agent with the highest priority score. A gated recurrent unit (GRU) serves as a crucial component throughout the decoding process, which integrates the current node features with a hidden representation of the decoding history to produce an updated hidden representation at each decoding step. Accordingly, 
\begin{equation}
   \pi_\theta(\mathbf{a}_t \mid \mathbf{s}_t)=\prod\nolimits_{i=1}^{|\mathcal{V}_t|} \pi_\theta\left(a_i \mid \mathbf{a}_t{^{<i}}, \mathbf{s}_t\right)
\end{equation}
Such an IAR design explicitly captures inter-agent dependencies by conditioning each agent's action on the actions assigned to previously decoded agents.

\subsubsection{Adversary branch.}
With the shared graph Transformer encoder, a parallel adversarial branch is designed to generate the hierarchical attacks. Conditioned on the guidance actions generated by the advisory policy, the adversary approximates the worst-case perturbations for all agents simultaneously. It hierarchically incorporates a delay head and a noise head. The delay head produces the mean of the delay attack distribution $\mu_i^\delta$ for each human-operated agent $i$, then the delay attack is resampled by $z_i^\delta \sim \mathcal{N}\left(\mu_i^\delta, \sigma^\delta\right)$ in the latent space. Similarly, the noise head further incorporates the delay attack embedding to produce $\mu_i^\varepsilon$, from which the noise attack is sampled in the same manner, i.e., $z_i^\varepsilon\sim\mathcal{N}(\mu_i^\varepsilon, \sigma^\varepsilon)$. Both standard deviations $\sigma^\delta$ and $\sigma^\varepsilon$ are globally shared learnable scalars. By jointly modeling the two attacks, the adversary can more effectively characterize their coupled worst-case effects. Notably, the latent variable $z$ is sampled from an unbounded Gaussian distribution, and is therefore transformed into a physically bounded perturbation using squashing functions,
\begin{equation}
    \begin{cases}
    \delta_i=\delta_{\max} \cdot \operatorname{sigmoid}\left(z_i^\delta\right) \\
    \varepsilon_i=\varepsilon_{\max} \cdot \tanh \left(z_i^{\varepsilon}\right),
    \end{cases}
\end{equation}
where the $\mathrm{sigmoid}$ function ensures that the delay is non-negative, while the $\mathrm{tanh}$ function ensures that the velocity bias is symmetrically bounded. Accordingly, each human-operated agent executes the perturbed action $a^\mathcal{H}_i=\delta_i(a_i)+\varepsilon_i$. By specifying the system-dependent action perturbation bounds $\delta_{\max}$ and $\varepsilon_{\max}$, the adversary policy actively explores worst-case adversarial attacks. This eliminates the need for a prior distribution over human operators' compliance errors, thereby improving the practical applicability of advisory autonomy.

\subsubsection{Learning objective.}
The training process can be formulated as a zero-sum game between the advisory and adversary policies. Specifically, the adversary policy $\nu_\phi$ searches for perturbations that empirically approximate the worst-case effects on the expected return, whereas the advisory policy $\pi_\theta$ aims to maximize it under these perturbations,
\begin{equation}
\begin{gathered}
\max _\theta \min _\phi \underset{\substack{\mathbf{a} \sim \pi_\theta\\\ \bm{\updelta},\bm{\upvarepsilon} \sim v_\phi}}{\mathbb{E}}\left[\sum\nolimits_t \gamma^t r\left(\mathbf{s}_t, \bm{\updelta}_t\left(\mathbf{a}_t\right)+\bm{\upvarepsilon}_t\right)\right] \\
\text{s.t.}\|\bm{\updelta}\|_{\infty} \leq \delta_{\max}, \|\bm{\upvarepsilon}\|_{\infty} \leq \varepsilon_{\max}
\end{gathered}
\end{equation}
wherein $\gamma\in(0,1]$ is a discount factor. We employ Proximal Policy Optimization (PPO) with an actor-critic architecture to update these two policies in a simultaneous manner. To prevent fine-grained individual reward signals from being diluted in sparse interaction graphs, centralized training with a parameter sharing scheme is designed to enable precise credit assignment to individual human-operated agents. 

Using generalized advantage estimation (GAE), the per-agent advantage is calculated as
\begin{equation}
    \begin{cases}
    A_{t, i}=\sum\nolimits_{l \geq 0}(\gamma \lambda)^l \xi_{i, t+l} \\
    \xi_{i, t}=r_{i, t}+\gamma V_{i, t+1}-V_{i, t}
    \end{cases}
\end{equation}
where $\lambda$ is the trace-decay coefficient, and $l$ indexes the time offset from step $t$. $\xi$ denotes the temporal-difference (TD) error. $V$ refers to the state value computed by the value head. At each timestep $t$, the clipped surrogate loss for the actor is
\begin{equation}
\mathcal{L}_{\mathrm{Actor}}(\theta)=-\mathbb{E}_i\left[\min \left(\rho_i A_i, \operatorname{clip}\left(\rho_i, 1\pm\epsilon\right)\cdot A_i\right)\right]
\end{equation}
where $\rho_i\!=\!\pi_\theta(a_i|\mathbf{a}_t{^{<i}}, \mathbf{s}_t)/\pi_{\theta'}(a_i|\mathbf{a}_t{^{<i}}, \mathbf{s}_t)$ is the importance sampling ratio that corrects the distributional mismatch between collecting data under the previous policy $\pi_{{\theta'}}$ and evaluating it under the current policy $\pi_\theta$. $\epsilon$ is the clip coefficient that ensures the training stability. Meanwhile, the value loss refines the critic's value estimates,
\begin{equation}
\mathcal{L}_{\mathrm{Critic}}(\theta)
=
\mathbb{E}_{i}
\left[
\beta_{\mathrm{val}}\cdot
\left(
V_i-\left(A_i+V_i^{\prime}\right)
\right)^2
\right].
\end{equation}
where $V'$ denotes value estimate computed from the previous critic, such that $A_i+V_i'$ forms the regression target. $\beta_{\mathrm{val}}\!=\!0.5$ is a weighting coefficient that balances the scales of the actor and critic loss terms. Moreover, an entropy loss function is designed to promote policy exploration,
\begin{equation}
\mathcal{L}_{\mathrm{Ent}}(\theta)=-\left(\beta_1\cdot\mathcal{H}^{\mathrm{node}}+\beta_2\cdot \mathcal{H}^{\mathrm{action}}\right)
\end{equation}
where $\mathcal{H}^{\mathrm{node}}$ and $\mathcal{H}^\mathrm{{action}}$ denote the entropy values of the output distributions produced by the node head and the action head, respectively.  $\beta_1\!=\!0.005$ and $\beta_2\!=\!0.01$ are the entropy coefficients that govern the strength of the entropy bonus.

The adversary aims to minimize the return of the advisory policy, and therefore, its policy update employs the negated advantage estimate, i.e., $\tilde{A}_i=-A_i$. Similarly, its clipped surrogate loss is
\begin{equation}
\mathcal{L}_{\mathrm{Adv}}(\phi)=-\mathbb{E}_i\left[\min \left(\tilde{\rho}_i \tilde{A}_i, \operatorname{clip}\left(\tilde{\rho}_i, 1 \pm \tilde{\epsilon}\right)\cdot \tilde{A}_i\right)\right]
\end{equation}
where $\tilde{\rho}_i=\nu_\phi(z_i^\delta,z_i^\varepsilon| \mathbf{s}, a_i)/\nu_{\phi'}(z_i^\delta,z_i^\varepsilon| \mathbf{s}, a_i)$ is the importance sampling ratio that corrects the distributional mismatch the previous policy $\nu_{\phi'}$ and the current policy $\nu_\phi$. $\tilde{\epsilon}$ is the clip coefficient that ensures training stability. Also, an entropy loss function is designed to encourage policy exploration,
\begin{equation}
\mathcal{L}_{\mathrm{Adv\text{-}ent}}(\phi)=-\beta_3\cdot\mathcal{H}^{\mathrm{dev}}
\end{equation}
where $\mathcal{H}^{\mathrm{dev}}$ is the entropy of the output distributions produced by the hierarchically structured attack heads, and $\beta_3\!=\!0.01$ is its corresponding coefficient. The total loss is formulated as
\begin{equation}
    \begin{cases} \mathcal{L}_{\mathrm{Advisory}}=\mathcal{L}_{\mathrm{Actor}}+\mathcal{L}_{\mathrm{Critic}}+\mathcal{L}_{\mathrm{Ent}} \\ \mathcal{L}_{\mathrm{Adversary}}=\mathcal{L}_{\mathrm{Adv}}+\mathcal{L}_{\mathrm{Adv\text{-}ent}}
    \end{cases}
\end{equation}
Notably, the adversary operates on detached representations to prevent gradient interference between the two policies.

\section{Experiments}
\subsection{Experimental Setup}
\subsubsection{Simulators.}
Two different transportation modalities are selected for the evaluation, that is, airport surface and roadway. Airport surface environment is modeled using the \textbf{OpenTaxi} simulator \cite{opentaxi}, with Changi International Airport serving as a case study. Departures and arrivals are assigned separate runways. Also, departing and arriving aircraft perform gate-to-runway and runway-to-gate taxiing, respectively. All aircraft routes are pre-planned using the A* algorithm. To reflect realistic operating conditions, airport surface traffic is limited to 15 concurrent aircraft. Roadway traffic is simulated using the \textbf{Highway-env} simulator \cite{highway-env} in a scenario modeled after Young Circle in Hollywood, Florida. It is an approximately 290-m-diameter roundabout with two entrances and two exits. We employ a single-lane configuration with at most 20 concurrent vehicles. Parameter settings for these two traffic environments, informed by empirical studies of human behavior \cite{Consiglio2010, Wu2019}, are listed in Table \ref{tab:config}.

\subsubsection{Baselines.}
For rule-based methods, we include First-Come-First-Served (FCFS) \cite{Dresner2008} and Spatiotemporal Priority-Based Coordination (SPC) \cite{Lv2021}. To ensure a fair comparison, all RL methods follow the same PPO-based training framework with an identical graph-based encoder. Two domain-randomization-integrated RL methods are adopted, denoted by DR-Uni and DR-Gau, where disturbances are sampled from uniform and Gaussian distributions, respectively. Group Distributionally Robust (GDR) RL optimizes the policy against the worst-case distribution over groups of human compliance patterns \cite{Xu2023}. Constrained Policy Optimization (CPO) improves traffic safety by maximizing policy performance subject to explicit constraints on expected cumulative safety costs \cite{Achiam2017}. All models are trained on a workstation equipped with two NVIDIA RTX 4090 GPUs.

\begin{table}[t]
	\centering
    \renewcommand{\arraystretch}{0.9}
	\begin{tabular}{l c c}
		\toprule
		  Parameters (Unit) & OpenTaxi & Highway-env \\
        \midrule
        Time step (s) & 5 & 1 \\ 
		  Guidance range (km/h) & [0, 40] & [0, 60] \\
        Guidance interval (km/h) & 10 & 5 \\
        Preview distance (m) & 300 & 100 \\
        $\Delta p_{\min}$ (m) & 30 & 10 \\
        $\Delta \tau_{\min}$ (s) & --- & 1.5 \\
        $\delta_{\max}$ (s) & 15 & 3 \\
        $\varepsilon_{\max}$ (km/h) & $\pm$6 & $\pm$3 \\
        \bottomrule
	\end{tabular}
    \caption{Configurations in two traffic environments.}
    \label{tab:config}
\end{table}
\subsubsection{Attack settings.}
We formulate four test settings to characterize varying levels of human operator compliance with the generated driving advisories. \textbf{Nominal}. All human-operated agents execute the recommended action perfectly at each time step, i.e., $\delta\!=\!0, \varepsilon\!=\!0$. \textbf{Uniform attack}. Each advisory action's response delay and execution perturbation are uniformly sampled as $\delta\!\sim\!\mathcal{U}[0,\delta_{\max}]$, $\varepsilon\!\sim\!\mathcal{U}[-\varepsilon_{\max},\varepsilon_{\max}]$. \textbf{Gaussian attack}. Each advisory action's response delay and execution perturbation are sampled from a truncated Gaussian distribution, i.e., $\delta\!\sim\!\mathcal{N}_\mathrm{T}[0,\delta_{\max}]$, $\varepsilon\!\sim\!\mathcal{N}_\mathrm{T}[-\varepsilon_{\max},\varepsilon_{\max}]$. \textbf{Extreme attack}. For each advisory action, a maximum-magnitude perturbation is selected at each time step, i.e., $\delta\!\leftarrow\!\delta_{\max}$, $\varepsilon\!\in\!\{-\varepsilon_{\max},\varepsilon_{\max}\}$. It is noted that advisory updates are suspended during the response-delay period.

\subsubsection{Metrics.}
We employ two metrics to evaluate the performance of advisory policies from different aspects. The \textbf{near-collision rate (NCR)} represents the ratio of near-collision events to all potential conflicts, which reflects the safety performance of traffic systems. A near-collision event is recorded when the spatial or temporal margin falls below its predefined thresholds $\Delta p_{\min}$, $\Delta \tau_{\min}$. \textbf{Throughput (TP)}, measured as the hourly number of agents reaching their destinations, indicates average traffic efficiency. To mitigate the influence of stochastic variability, each metric is computed over a 1-hour simulation horizon.

\subsection{Comparative Evaluation}
\begin{table*}[h]
    \renewcommand{\arraystretch}{0.9}
    \setlength{\aboverulesep}{0.3ex}
    \setlength{\belowrulesep}{0.7ex}
    \small
    \centering
    \begin{tabular}{@{\hspace{5pt}}cccccccccc@{}}
        \toprule
        & \multirow{2}{*}{Method}
        & \multicolumn{2}{c}{Nominal}
        & \multicolumn{2}{c}{Uniform}
        & \multicolumn{2}{c}{Gaussian}
        & \multicolumn{2}{c}{Extreme} \\
        \cmidrule(lr){3-4}
        \cmidrule(lr){5-6}
        \cmidrule(lr){7-8}
        \cmidrule(lr){9-10}

        & 
        & NCR[\%] & TP[num./h]
        & NCR[\%] & TP[num./h]
        & NCR[\%] & TP[num./h]
        & NCR[\%] & TP[num./h] \\
        \midrule

        \multirow{7}{*}{\shortstack{Airport\\surface}}

        & FCFS
        & 0.0 & 42.7 
        & 0.0\change{(+0.0)} & 38.5\change{(--4.2)}
        & 0.0\change{(+0.0)} & 40.1\change{(--2.6)}
        & 0.0\change{(+0.0)} & 35.5\change{(--7.2)} \\

        & SPC
        & 0.0 & 44.1
        & 0.0\change{(+0.0)} & 40.9\change{(--3.2)}
        & 0.0\change{(+0.0)} & 41.5\change{(--2.6)}
        & 0.0\change{(+0.0)} & 37.1\change{(--7.0)} \\ 
        
        \cmidrule{2-10}

        & DR-Uni
        & \textbf{0.0} & 60.6
        & \textbf{0.0\change{(+0.0)}} & \textbf{56.3\change{(--4.3)}}
        & \underline{0.1\change{(+0.1)}} & 53.1\change{(--7.5)}
        & 0.8\change{(+0.8)} & 48.9\change{(--11.7)} \\

        & DR-Gau
        & \textbf{0.0} & \underline{61.4}
        & 0.2\change{(+0.2)} & 51.8\change{(--9.6)}
        & \textbf{0.0\change{(+0.0)}} & \textbf{56.5}\change{(--4.9)}
        & 1.3\change{(+1.3)} & 45.4\change{(--16.0)} \\

        & GDR
        & \textbf{0.0} & 58.9
        & 0.2\change{(+0.2)} & 54.6\textbf{\change{(--4.3)}}
        & 0.2\change{(+0.2)} & 55.3\textbf{\change{(--3.6)}}
        & \underline{0.6\change{(+0.6)}} & \underline{52.2\change{(--6.7)}} \\

        & CPO
        & \textbf{0.0} & \textbf{62.0}
        & 0.4\change{(+0.4)} & 50.1\change{(--11.9)}
        & 0.3\change{(+0.3)} & 48.2\change{(--13.8)}
        & 1.7\change{(+1.7)} & 43.4\change{(--18.6)} \\

        & HA2
        & \textbf{0.0} & 59.3
        & \underline{0.1\change{(+0.1)}} & \underline{54.8\change{(--4.5)}}
        & \textbf{0.0\change{(+0.0)}} & \underline{55.4\change{(--3.9)}}
        & \textbf{0.2\change{(+0.2)}} & \textbf{53.5\change{(--5.8)}} \\

        \midrule

        \multirow{7}{*}{Roadway}
 
        & FCFS
        & 0.0 & 533.6
        & 0.0\change{(+0.0)} & 518.5\change{(--15.1)}
        & 0.0\change{(+0.0)} & 521.4\change{(--12.2)}
        & 0.2\change{(+0.2)} & 494.0\change{(--39.6)} \\

        & SPC
        & 0.0 & 561.7
        & 0.1\change{(+0.1)} & 535.0\change{(--26.7)}
        & 0.1\change{(+0.1)} & 546.8\change{(--14.9)}
        & 0.1\change{(+0.1)} & 507.8\change{(--53.9)} \\ 
        
        \cmidrule{2-10}

        & DR-Uni
        & \underline{0.1} & 730.1
        & \textbf{0.2\change{(+0.1)}} & \textbf{705.0\change{(--25.1)}}
        & 0.6\change{(+0.5)} & 692.4\change{(--37.7)}
        & 2.3\change{(+2.2)} & 551.4\change{(--178.7)} \\

        & DR-Gau
        & 0.2 & \underline{743.2}
        & 0.6\change{(+0.4)} & 656.5\change{(--86.7)}
        & \underline{0.3}\textbf{\change{(+0.1)}} & \textbf{727.9}\underline{\change{(--15.3)}}
        & 2.7\change{(+2.5)} & 543.5\change{(--199.7)} \\
											
        & GDR
        & 0.2 & 709.7
        & 0.5\change{(+0.3)} & 660.7\change{(--49.0)}
        & 0.4\underline{\change{(+0.2)}} & 681.1\change{(--28.6)}
        & \underline{1.7\change{(+1.5)}} & \underline{608.3\change{(--101.4)}} \\

        & CPO
        & \textbf{0.0} & \textbf{749.1}
        & 0.9\change{(+0.9)} & 649.6\change{(--99.5)}
        & 1.3\change{(+1.3)} & 660.5\change{(--88.6)}
        & 3.1\change{(+3.1)} & 509.6\change{(--239.5)} \\

        & HA2
        & \underline{0.1} & 710.2
        & \underline{0.3\change{(+0.2)}} & \underline{676.9\change{(--33.3)}}
        & \textbf{0.2\change{(+0.1)}} & \underline{697.1}\textbf{\change{(--13.1)}}
        & \textbf{0.9\change{(+0.8)}} & \textbf{635.2\change{(--75.0)}} \\

        \bottomrule
    \end{tabular}%
    \caption{Performance comparison under different human compliance errors in the airport surface and roadway environments.}
    \label{tab:comparison}
\end{table*}
We first present the quantitative analysis, and the comprehensive results are presented in Table \ref{tab:comparison}. 

\textbf{Safety \& Efficiency.} Both rule-based methods consistently achieve high safety across all scenarios, with the maximum NCR remaining no greater than 0.2\%. However, this comes at the cost of significantly lower throughput. In contrast, data-driven methods aim to ensure safety with minimal compromise to throughput. Under the extreme attack setting, HA2 achieves the strongest performance in Airport surface (NCR=0.2\%, TP=53.5) and Roadway (NCR=0.9\%, TP=635.2) environments. DR-Uni and DR-Gau outperform under their respective attacks due to the prior knowledge of the attack distributions. Nevertheless, HA2 consistently delivers the second-best across these attack settings.
\begin{figure}[t]
   \centering
   \includegraphics[width=1\columnwidth]{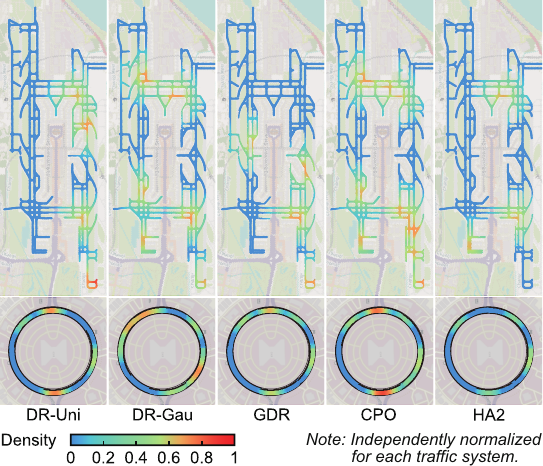} 
   \caption{Spatial distribution of near-collisions under the extreme attack in airport surface and roadway environments.}
   \label{heatmap}
\end{figure}

\textbf{Robustness.} We evaluate the robustness of data-driven policies by quantifying the performance degradation under different attack settings relative to the nominal one. HA2 limits the safety degradation, measured by the increase in NCR, to within 0.2 percentage points in most scenarios. Although the NCR increases by 0.8 percentage points under the extreme attack in the Roadway environment, this degradation is still 46.7\% lower than that of the second-best method. In terms of throughput, HA2 also exhibits maximum decreases of only 9.8\% and 10.6\% in the Airport Surface and Roadway environments, respectively, both significantly smaller than those of the other methods. While HA2 is relatively unremarkable under the nominal setting, it remains stable across various patterns of imperfect human compliance.

Then, we provide a qualitative analysis of the spatial distribution of near-collisions under the extreme attack, as shown in Figure \ref{heatmap}. In the airport surface environment, near-collisions are primarily concentrated around the departure area and intersections. HA2 guides agents to maintain greater spacing within the queue by explicitly incorporating worst-case perturbations, thereby resulting in almost no near-collisions in the departure area. A similar pattern emerges in the roadway environment, wherein most baseline methods struggle to coordinate vehicles in entry/exit areas involving both following and crossing conflicts. In contrast, HA2 achieves more effective coordination among agents, promoting a more evenly distributed traffic pattern and substantially reducing the occurrence of near-collisions.

\subsection{Ablation Studies}
\subsubsection{Adversary-wise impact.}
Two adversary structures, i.e., independent and flat joint, are compared to evaluate the effectiveness of the hierarchical attack head, as shown in Table \ref{tab:adversary}. It is seen that policies trained with different adversaries achieve comparable performance under nominal conditions. However, the policy trained with an independent adversarial head exhibits more pronounced performance degradation across the attack settings, since it fails to reflect the inherent temporal dependence between response delay and execution deviation. In contrast, hierarchical adversary’s structured inductive bias enables it to capture conditional dependencies in realistic human compliance errors, thereby effectively exploring behaviorally plausible adversarial perturbations to improve policy robustness.
\begin{table*}[h]
    \renewcommand{\arraystretch}{0.9}
    \small
    \centering
    \begin{tabular}{@{\hspace{5pt}}cccccccccc@{}}
        \toprule
        & \multirow{2}{*}{Adversary}
        & \multicolumn{2}{c}{Nominal}
        & \multicolumn{2}{c}{Uniform}
        & \multicolumn{2}{c}{Gaussian}
        & \multicolumn{2}{c}{Extreme} \\
        \cmidrule(lr){3-4}
        \cmidrule(lr){5-6}
        \cmidrule(lr){7-8}
        \cmidrule(lr){9-10}

        &
        & NCR[\%] & TP[num./h]
        & NCR[\%] & TP[num./h]
        & NCR[\%] & TP[num./h]
        & NCR[\%] & TP[num./h] \\
        \midrule
        
        \multirow{3}{*}{\shortstack{Airport\\surface}}
        
        & Independent & \textbf{0.0} & 58.9
        & 0.2\change{(+0.2)} & 51.7\change{(--7.2)}
        & 0.1\change{(+0.1)} & 52.7\change{(--6.2)}
        & 1.1\change{(+1.1)} & 47.6\change{(--11.3)} \\

        & Flat joint
        & \textbf{0.0} & \textbf{59.7}
        & \textbf{0.1\change{(+0.1)}} & 53.9\change{(--5.8)}
        & 0.1\change{(+0.1)} & 54.9\change{(--4.8)}
        & 0.4\change{(+0.4)} & 52.3\change{(--7.4)} \\

        & Hierarchical
        & \textbf{0.0} & 59.3
        & \textbf{0.1\change{(+0.1)}} & \textbf{54.8\change{(--4.5)}}
        & \textbf{0.0\change{(+0.0)}} & \textbf{55.4\change{(--3.9)}}
        & \textbf{0.2\change{(+0.2)}} & \textbf{53.5\change{(--5.8)}} \\

        \midrule

        \multirow{3}{*}{Roadway}
        
        & Independent
        & \textbf{0.1} & 711.4
        & 0.7\change{(+0.6)} & 651.2\change{(--60.2)}
        & 0.3\change{(+0.2)} & 671.4\change{(--40.0)}
        & 2.1\change{(+2.0)} & 558.7\change{(--152.7)} \\

        & Flat joint
        & \textbf{0.1} & \textbf{713.7}
        & 0.4\change{(+0.3)} & 667.6\change{(--46.1)}
        & \textbf{0.2\change{(+0.1)}} & 688.5\change{(--25.2)}
        & 1.2\change{(+1.1)} & 613.9\change{(--99.8)} \\

        & Hierarchical
        & \textbf{0.1} & 710.2
        & \textbf{0.3\change{(+0.2)}} & \textbf{676.9\change{(--33.3)}}
        & \textbf{0.2\change{(+0.1)}} & \textbf{697.1\change{(--13.1)}}
        & \textbf{0.9\change{(+0.8)}} & \textbf{635.2\change{(--75.0)}} \\

        \bottomrule
    \end{tabular}%
    \caption{Performance comparison under different adversaries in the airport surface and roadway environments.}
    \label{tab:adversary}
\end{table*}

\subsubsection{Component-wise impact.}
\begin{table*}[t]
    \centering
    \small
    \renewcommand{\arraystretch}{0.9}
    \setlength{\aboverulesep}{0.3ex}
    \setlength{\belowrulesep}{0.7ex}
    \begin{tabular}{cc@{\hspace{5pt}}c*{4}{cc}}
        \toprule
        & \multirow{2}{*}{IAR} 
        & \multirow{2}{*}{Adv.}
        & \multicolumn{2}{c}{Nominal}
        & \multicolumn{2}{c}{Uniform}
        & \multicolumn{2}{c}{Gaussian}
        & \multicolumn{2}{c}{Extreme} \\
        
        \cmidrule(lr){4-5}
        \cmidrule(lr){6-7}
        \cmidrule(lr){8-9}
        \cmidrule(lr){10-11}
        
        & & & NCR[\%] & TP[num./h]
        & NCR[\%] & TP[num./h]
        & NCR[\%] & TP[num./h]
        & NCR[\%] & TP[num./h] \\
        
        \midrule

        \multirow{4}{*}{\shortstack{Airport\\surface}}
        
        & $\times$ & $\times$
        & 0.1 & 57.8
        & 0.6\change{(+0.5)} & 40.3\change{(--17.5)}
        & 0.4\change{(+0.3)} & 41.9\change{(--15.9)}
        & 2.6\change{(+2.5)} & 36.0\change{(--21.8)} \\
        
        & $\times$ & $\checkmark$
        & \textbf{0.0} & 55.8 
        & \textbf{0.1\change{(+0.1)}} & 51.6\textbf{\change{(--4.2)}}
        & \textbf{0.0\change{(+0.0)}} & 52.0\textbf{\change{(--3.8)}}
        & 0.4\change{(+0.4)} & 49.6\change{(--6.2)} \\
 
        & $\checkmark$ & $\times$
        & 0.1 & \textbf{61.6}
        & 0.5\change{(+0.4)} & 44.7\change{(--16.9)} 
        & 0.2\change{(+0.1)} & 45.4\change{(--16.2)} 
        & 2.3\change{(+2.2)} & 41.1\change{(--20.5)}  \\

        \rowcolor{gray!15}\cellcolor{white}
        & $\checkmark$ & $\checkmark$     
        & \textbf{0.0} & 59.3
        & \textbf{0.1\change{(+0.1)}} & \textbf{54.8}\change{(--4.5)}
        & \textbf{0.0\change{(+0.0)}} & \textbf{55.4}\change{(--3.9)}
        & \textbf{0.2\change{(+0.2)}} & \textbf{53.5\change{(--5.8)}}  \\     
        
        \midrule        

        \multirow{4}{*}{Roadway}
        
        & $\times$ & $\times$
        & 0.3 & 722.4
        & 1.1\change{(+0.8)} & 624.5\change{(--97.9)}
        & 1.0\change{(+0.7)} & 654.1\change{(--68.3)}
        & 3.2\change{(+2.9)} & 549.4\change{(--173.0)} \\
        
        & $\times$ & $\checkmark$
        & \textbf{0.1} & 698.2
        & 0.5\change{(+0.4)} & 662.3\change{(--35.9)}
        & 0.3\change{(+0.2)} & 677.8\change{(--20.4)}
        & 1.3\change{(+1.2)} & 626.7\textbf{\change{(--71.5)}} \\

        & $\checkmark$ & $\times$
        & 0.2 & \textbf{740.6}
        & 0.8\change{(+0.6)} & 649.0\change{(--91.6)}
        & 0.6\change{(+0.4)} & 669.3\change{(--71.3)}
        & 2.8\change{(+2.6)} & 574.1\change{(--166.5)} \\

        \rowcolor{gray!15}\cellcolor{white}
        & $\checkmark$ & $\checkmark$
        & \textbf{0.1} & 710.2
        & \textbf{0.3\change{(+0.2)}} & \textbf{676.9\change{(--33.3)}}
        & \textbf{0.2\change{(+0.1)}} & \textbf{697.1\change{(--13.1)}}
        & \textbf{0.9\change{(+0.8)}} & \textbf{635.2}\change{(--75.0)} \\
        
        \bottomrule
    \end{tabular}%
    \caption{Ablation on HA2 components under varying human compliance errors in airport surface and roadway environments.}
    \label{tab:ablation}
\end{table*}
\begin{figure}[t]
    \centering
    \includegraphics[width=1\columnwidth]{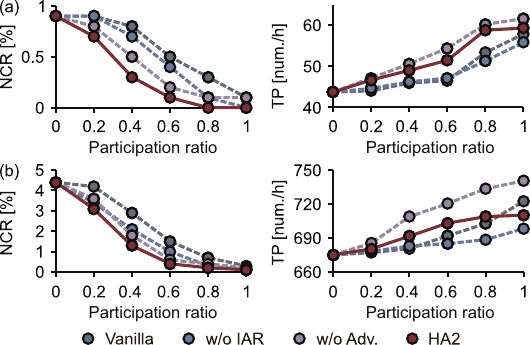} 
    \caption{Ablation study on the components of HA2 across different ratios of advisory-compliant human-operated agents. (a) Airport surface. (b) Roadway.}
    \label{fig:ratio}
\end{figure}
Four variants, namely vanilla, w/o IAR, w/o Adversary (Adv.), and HA2, are compared to examine the contribution of each component, as presented in Table \ref{tab:ablation}. Across different attack settings, policies with the Adv. component exhibit NCR increases of at most 1.2 percentage points, whereas those without it experience larger increases of 2.2--2.9 percentage points under extreme attacks. Meanwhile, the throughput of policies with the Adv. component decreases by at most 6.2 and 71.5 in Airport Surface and Roadway environments, respectively, which are less than half of those without this component. The results indicate that the policies' robustness to imperfect human compliance primarily stems from the Adv. component. At a comparable safety level, the IAR component improves TP through better coordination of agents' movements. However, the pronounced NCR increase diminishes its TP gains under attack settings.

\subsubsection{Sensitivity analysis.}
We further evaluate the effectiveness of HA2 across varying proportions of advisory-compliant human-operated agents under the nominal setting, as shown in Figure \ref{fig:ratio}. Non-compliant agents are simulated using the enhanced Intelligent Driving Model (E-IDM) \cite{Sharath2020}, with randomly sampled aggressiveness levels to represent heterogeneous behaviors. Policies with the Adv. component exhibit slightly lower TP across most participation ratios, suggesting that the improved robustness is accompanied by more conservative behavior. With the IAR component, even a 20\% participation ratio yields clear improvements over pure E-IDMs, and most of the achievable gains are already realized at an 80\% participation ratio. The results indicate that the IAR component effectively coordinates advisory-compliant human-operated agents and remains effective across varying participation ratios.

\section{Conclusions}
This paper presented a robust HA2 RL framework for advisory autonomy, which addresses two primary sources of human operators' variability, including imperfect advisory execution and inconsistent advisory participation. In both airport surface and roadway environments, our approach maintains favorable performance in terms of safety and throughput. Under different human compliance patterns, HA2 exhibits stronger robustness than competing baselines. Moreover, it remains effective as the proportion of advisory-compliant human-operated agents varies, achieving clear gains even at low participation ratios. Future work will explore the generalization of the proposed action-adversarial learning framework to other traffic systems, e.g., port vessel operations. Also, vision-language models' potential to support behavior planning with richer semantic information can be examined.

\clearpage
\section*{Acknowledgments}
This research was supported by the Civil Aviation Authority of Singapore under the Aviation Transformation Programme. Any opinions, findings and conclusions or recommendations expressed in this material are those of the authors and do not necessarily reflect the official views of the Civil Aviation Authority of Singapore.

\appendix
\bibliography{aaai2027}

@ARTICLE{Cho2026,
  author={Cho, Jung-Hoon and Li, Sirui and Kim, Jeongyun and Wu, Cathy},
  journal={IEEE Trans. Robot.}, 
  title={Temporal Transfer Learning for Traffic Optimization with Coarse-Grained Advisory Autonomy}, 
  year={2026},
  volume={42},
  number={},
  pages={20-38},
  }

@ARTICLE{Kim2025,
  author={Kim, Jeongyun and Cho, Jung-Hoon and Wu, Cathy},
  journal={IEEE Trans. Intell. Transp. Syst.}, 
  title={Reinforcement Learning for Robust Advisories Under Driving Compliance Errors}, 
  year={2025},
  volume={26},
  number={6},
  pages={7780-7791},
  }

@ARTICLE{Li2024,
  author={Li, Sirui and Dong, Roy and Wu, Cathy},
  journal={IEEE Trans. Control Netw. Syst.}, 
  title={Integrated Analysis of Coarse-Grained Guidance for Traffic Flow Stability}, 
  year={2024},
  volume={11},
  number={3},
  pages={1382-1394},
  }

@ARTICLE{Chen2022,
  author={Chen, Yutao and Lazar, Mircea},
  journal={IEEE Trans. Circuits Syst. II Express Briefs}, 
  title={Driving Mode Advice for Eco-Driving Assistance System With Driver Reaction Delay Compensation}, 
  year={2022},
  volume={69},
  number={1},
  pages={134-138},
  }

@article{Olusayo2021,
    author = {Olusayo Obajemu and Mahdi Mahfouf and Lohithaksha M. Maiyar and Abrar Al-Hindi and Michal Weiszer and Jun Chen},
    title = {Real-Time Four-Dimensional Trajectory Generation Based on Gain-Scheduling Control and a High-Fidelity Aircraft Model},
    journal = {Engineering},
    volume = {7},
    number = {4},
    pages = {495-506},
    year = {2021},
    }

@inproceedings{Shi2021,
  author = {Shi, Yunsheng and Huang, Zhengjie and Feng, Shikun and Zhong, Hui and Wang, Wenjing and Sun, Yu},
  title = {Masked Label Prediction: Unified Message Passing Model for Semi-Supervised Classification},
  booktitle = {Proc. Int. Joint Conf. Artif. Intell.},
  pages = {1548--1554},
  year = {2021},
}

@misc{highway-env,
  author = {Leurent, Edouard},
  title = {An Environment for Autonomous Driving Decision-Making},
  year = {2018},
  publisher = {GitHub},
  journal = {GitHub repository},
  howpublished = {\url{https://github.com/Farama-Foundation/HighwayEnv}},
}

@misc{opentaxi,
  author = {Ali, Hasnain and Yang, Haohan and Pham, Duc-Thinh and Alam, Sameer},
  title = {OpenTaxi: Open-Source Modular Simulator for Airport Surface Operations},
  year = {2025},
  publisher = {GitHub},
  journal = {GitHub repository},
  howpublished = {\url{https://github.com/ATMRI-NTU/OpenTaxi}},
}

@article{Hasan2024,
  author={Hasan, Aamir and Chakraborty, Neeloy and Chen, Haonan and Cho, Jung-Hoon and Wu, Cathy and Driggs-Campbell, Katherine},
  title={Cooperative advisory residual policies for congestion mitigation},
  journal={ACM J. Auton. Transport. Syst.},
  volume={2},
  number={2},
  pages={1--31},
  year={2024},
}

@ARTICLE{Pham2022,
  author={Pham, Duc-Thinh and Tran, Thanh-Nam and Alam, Sameer and Duong, Vu N.},
  title={A Generative Adversarial Imitation Learning Approach for Realistic Aircraft Taxi-Speed Modeling}, 
  journal={IEEE Trans. Intell. Transp. Syst.}, 
  year={2022},
  volume={23},
  number={3},
  pages={2509-2522},
  }

@article{Soltani2020,
    author = {Mojdeh Soltani and Sobhan Ahmadi and Ali Akgunduz and Nadia Bhuiyan},
    title = {An eco-friendly aircraft taxiing approach with collision and conflict avoidance},
    journal = {Transp. Res. Part C Emerg. Technol.},
    volume = {121},
    pages = {102872},
    year = {2020},
}

@article{Evertse2017,
    author = {C. Evertse and H.G. Visser},
    title = {Real-time airport surface movement planning: Minimizing aircraft emissions},
    journal = {Transp. Res. Part C Emerg. Technol.},
    volume = {79},
    pages = {224-241},
    year = {2017},
}

@inproceedings{Tessler2019,
  author={Tessler, Chen and Efroni, Yonathan and Mannor, Shie},
  title={Action robust reinforcement learning and applications in continuous control},
  booktitle={Proc. Int. Conf. Mach. Learn.},
  pages={6215--6224},
  year={2019},
  organization={PMLR}
}

@article{Liu2024,
    author = {Liu, Guanlin and Zhou, Zhihan and Liu, Han and Lai, Lifeng},
    title = {Efficient Action Robust Reinforcement Learning with Probabilistic Policy Execution Uncertainty},
    journal = {Trans. Mach. Learn. Res.},
    year = {2024},
}

@article{Dresner2008,
  title={A multiagent approach to autonomous intersection management},
  author={Dresner, Kurt and Stone, Peter},
  journal={J. Artif. Intell. Res.},
  volume={31},
  pages={591--656},
  year={2008}
}

@article{Lv2021,
  title={A priority tree based coordination method for intelligent and connected vehicles at unsignalized intersections},
  author={Lv, Dongxin and Wuniri, Qiqige and Chu, Wenbo and Yu, Huilong and Du, Xiaoping},
  journal={IET Intell. Transp. Syst.},
  volume={15},
  number={8},
  pages={1053--1063},
  year={2021}
}

@inproceedings{Xu2023,
  title={Group distributionally robust reinforcement learning with hierarchical latent variables},
  author={Xu, Mengdi and Huang, Peide and Niu, Yaru and Kumar, Visak and Qiu, Jielin and Fang, Chao and Lee, Kuan-Hui and Qi, Xuewei and Lam, Henry and Li, Bo and Zhao, Ding},
  booktitle={Proc. Int. Conf. Artif. Intell. Stat.},
  pages={2677--2703},
  year={2023}
}

@inproceedings{Achiam2017,
  title={Constrained policy optimization},
  author={Achiam, Joshua and Held, David and Tamar, Aviv and Abbeel, Pieter},
  booktitle={Proc. Int. Conf. Mach. Learn.},
  pages={22--31},
  year={2017}
}

@inproceedings{Bhardwaj2026,
  title={Self-regulating cars: Automating traffic control in free flow road networks},
  author={Bhardwaj, Ankit and Asim, Rohail and Chauhan, Sachin Kumar and Zaki, Yasir and Subramanian, Lakshmi},
  booktitle={Proc. AAAI Conf. Artif. Intell.},
  volume={40},
  pages={38242--38251},
  year={2026}
}

@ARTICLE{Ilahi2022,
  author={Ilahi, Inaam and Usama, Muhammad and Qadir, Junaid and Janjua, Muhammad Umar and Al-Fuqaha, Ala and Hoang, Dinh Thai and Niyato, Dusit},
  journal={IEEE Trans. Artif. Intell.}, 
  title={Challenges and Countermeasures for Adversarial Attacks on Deep Reinforcement Learning}, 
  year={2022},
  volume={3},
  number={2},
  pages={90-109}
  }

@inproceedings{Jin2023,
    author = {Jin, Yilun and Chen, Kai and Yang, Qiang},
    title = {Transferable Graph Structure Learning for Graph-based Traffic Forecasting Across Cities},
    year = {2023},
    booktitle = {Proc. ACM SIGKDD Conf. Knowl. Discov. Data Min.},
    pages = {1032–1043},
    numpages = {12},
}

@INPROCEEDINGS{Jameel2023,
  author={Jameel, Mohsan and Tyburzy, Lukas and Gerdes, Ingrid and Pick, Andreas and Hunger, Robert and Christoffels, Lothar},
  booktitle={Proc. IEEE/AIAA Digit. Avion. Syst. Conf.}, 
  title={Enabling Digital Air Traffic Controller Assistant through Human-Autonomy Teaming Design}, 
  year={2023},
  pages={1-9},
}

@article{Moos2022,
  title={Robust reinforcement learning: A review of foundations and recent advances},
  author={Moos, Janosch and Hansel, Kay and Abdulsamad, Hany and Stark, Svenja and Clever, Debora and Peters, Jan},
  journal={Mach. Learn. Knowl. Extr.},
  volume={4},
  number={1},
  pages={276--315},
  year={2022},
}

@article{Asadi2021,
  title={A systematic literature review of vehicle speed assistance in intelligent transportation system},
  author={Asadi, Mehrdad and Fathy, Mahmood and Mahini, Hamidreza and Rahmani, Amir Masoud},
  journal={IET Intell. Transp. Syst.},
  volume={15},
  number={8},
  pages={973--986},
  year={2021},
}

@article{Sharath2020,
    title = {Enhanced intelligent driver model for two-dimensional motion planning in mixed traffic},
    journal = {Transp. Res. Part C Emerg. Technol.},
    volume = {120},
    pages = {102780},
    year = {2020},
    author = {Sharath, M. N. and Velaga, Nagendra R.},
}

@article{Wu2019,
    title = {Exploring the effects of critical driving situations on driver perception time (PT) using SHRP2 naturalistic driving study data},
    journal = {Accid. Anal. Prev.},
    volume = {128},
    pages = {94--102},
    year = {2019},
    author = {Wu, Kun-Feng and Lin, Ya-Jin},
}

@INPROCEEDINGS{Consiglio2010,
  booktitle = {Proc. Int. Congr. Aeronaut. Sci.},
  title = {Human in the Loop Simulation Measures of Pilot Response Delay in a Self-Separation Concept of Operations},
  year = {2010},
  pages = {1-9},
  author = {Consiglio, M. C. and Wilson, S. R. and Sturdy, James and Murdoch, J. L. and Wing, D. J.},
}

@article{Yang2026,
    title = {Human-guided continual learning for multifaceted improvement of self-driving vehicles},
    journal = {Nat. Commun.},
    volume = {17},
    pages = {10779},
    year = {2026},
    author = {Yang, H. and Zhou, Y. and Hu, X. and Liu, H. and Chen, C. and Lv, C.},
}

\end{document}